%% file: paper.tex
\documentclass[conference]{IEEEtran}
\IEEEoverridecommandlockouts
\usepackage{times}

\usepackage[numbers,sort&compress]{natbib}
\usepackage{multicol}
\input{draft/macros}
\usepackage[bookmarks=true]{hyperref}
\hypersetup{pdftitle={Model-Based Reinforcement Learning Through Hybrid Transitions}, pdfauthor={Noam Smilovich, Daniel Polani, Stas Tiomkin}}

\input{draft/fig_model}
\makeatletter
\let\titleblock\@maketitle
\renewcommand{\@maketitle}{\vskip-11pt\titleblock%
  \begin{center}
    \input{draft/fig_model_body}    \captionof{figure}{\textbf{From a simulator's rollout to a contact-aware policy gradient.} (1)~At every physics step the simulator gives the contact gap, the contact force, the state $x$ and the acceleration. (2)~In that order they are interpreted as the guard, mode, reset and dynamics of a hybrid model (Section~\ref{sec:method_mjx}). A new contact is a hybrid event whose time shifts by $\delta\tau$ when the policy parameters $\theta$ change by $\delta\theta$, while automatic differentiation holds it fixed. (3)~The forward pass is unchanged. In the backward pass, the saltation matrix $\Xi$ enters between the Jacobians $\partial$ of the physics steps around each new contact.}%
    \label{fig:model}%
  \end{center}\vspace{-1.5ex}\vspace{-12pt}}
\makeatother

\ifdefined\pdfsuppressptexinfo\pdfsuppressptexinfo=-1\fi
\begin{document}

\title{Model-Based Reinforcement Learning\\Through Hybrid Transitions}

\author{Noam Smilovich$^{1}$, Daniel Polani$^{2}$ and Stas Tiomkin$^{1}$%
\thanks{$^{1}$Noam Smilovich and Stas Tiomkin are with the Department of Computer Science, Texas Tech University, Lubbock, TX, USA \texttt{\{noam.smilovich, stas.tiomkin\}@ttu.edu}}%
\thanks{$^{2}$Daniel Polani is with the Department of Computer Science, University of Hertfordshire, Hatfield, UK \texttt{d.polani@herts.ac.uk}}%
}

\maketitle
\setcounter{figure}{1}

\begin{abstract}
First-order model-based reinforcement learning (MBRL) trains robot policies efficiently by propagating gradients through a differentiable simulator.
Contact-rich dynamics, however, are hybrid, and even a soft-contact simulator such as MuJoCo switches on contact forces abruptly when a contact engages.
For a given policy, a small change in the parameters leads to a small change in the actions that, however, triggers a corresponding shift in contact times.
Standard automatic differentiation ignores this effect and holds every contact time fixed. This drops a first-order term at every transition.
Hybrid systems theory accounts for shifted transition times with the saltation matrix, which in recent work was chained through open-loop trajectories.
We extend this correction to closed-loop policies and show that it reduces to a local change in backpropagation at each transition, applying in principle to any method that differentiates through a simulator.
Every quantity needed for the correction is extracted directly from MuJoCo MJX and inserted strictly in the backward pass, leaving the forward physics unchanged.
We regularize the correction at grazing and resting contacts, and an ablation study was conducted to show that this regularization is necessary.
We demonstrate the method on two commercial robots in simulation. On the Unitree Go1 quadruped and G1 humanoid, the short-horizon actor-critic algorithm (SHAC) reaches about 20\% higher mean return with the corrected gradient than with the standard one, and none of its runs fail, against a quarter of the standard runs on the G1.
It reaches similar returns with 21--64x fewer samples than PPO and 3--8x fewer than SAC.
Project~page: {\hypersetup{pdfborder={0 0 0}}\urlstyle{same}\color{magenta}\url{https://mbrl-through-hybrid-transitions.netlify.app}}
\end{abstract}

\IEEEpeerreviewmaketitle

\input{draft/intro}

\input{draft/background}
\input{draft/method}
\input{draft/experiments}
\input{draft/conclusion}

\clearpage

\bibliographystyle{unsrtnat}
\bibliography{references}

\end{document}

%% file: draft/macros.tex
\usepackage{amsmath}
\usepackage{amssymb}
\usepackage{amsthm}
\usepackage{xcolor}
\usepackage{graphicx}
\usepackage{booktabs}
\usepackage{array}
\usepackage{placeins}
\usepackage{tikz}
\usetikzlibrary{positioning, arrows.meta, calc, fit, backgrounds, decorations.pathmorphing}
\usepackage[caption=false,font=footnotesize]{subfig}

\newtheorem{lemma}{Lemma}

\newcommand{\precite}[1]{\cite[#1]{smilovich2026empowerment}}
\newcommand{\lead}[1]{\textbf{#1.}}

\InputIfFileExists{figures/seeds.tex}{}{\newcommand{\nseeds}{20}\newcommand{\ntimed}{5}}
\definecolor{inkC}{HTML}{1E293B}
\definecolor{mutedC}{HTML}{64748B}
\definecolor{cardC}{HTML}{F8FAFC}
\definecolor{edgeC}{HTML}{E2E8F0}
\definecolor{warmC}{HTML}{D97706}
\definecolor{tealC}{HTML}{0D9488}
\definecolor{badC}{HTML}{E11D48}
\usepackage{capt-of}

%% file: figures/seeds.tex
\newcommand{\nseeds}{20}

\newcommand{\ntimed}{5}

%% file: draft/fig_model_body.tex
\begin{tikzpicture}[>={Stealth[length=4.5pt, width=4pt]}, x=1cm, y=1cm,
    every node/.style={font=\sffamily\scriptsize, text=inkC, inner sep=1.5pt},
    card/.style={fill=cardC, draw=edgeC, line width=0.6pt, rounded corners=5pt},
    inset/.style={fill=white, draw=edgeC, line width=0.6pt, rounded corners=3pt},
    badge/.style={circle, fill=inkC, text=white, font=\sffamily\bfseries\scriptsize, inner sep=0pt, minimum size=0.36cm},
    head/.style={anchor=base west, font=\sffamily\bfseries\small, inner sep=0pt},
    sub/.style={anchor=base west, text=mutedC, inner sep=0pt},
    key/.style={font=\sffamily\bfseries\scriptsize},
    quiet/.style={text=mutedC},
    link/.style={line width=4pt, line cap=round, inkC},
    joint/.style={draw=inkC, line width=0.7pt, fill=white},
    box/.style={draw=inkC, line width=0.7pt, rounded corners=2.5pt, fill=white, align=center, inner sep=3pt, minimum height=0.8cm},
    connector/.style={->, mutedC, line width=1.2pt},
    rowarrow/.style={->, mutedC, line width=0.9pt, >={Stealth[length=3.5pt, width=3.2pt]}},
    fwd/.style={->, inkC, line width=0.8pt},
    bwd/.style={->, mutedC, line width=0.9pt, dash pattern=on 3pt off 2pt},
    jac/.style={draw=inkC, line width=0.6pt, rounded corners=1.5pt, fill=white, minimum width=0.42cm, minimum height=0.32cm, inner sep=0pt}]
  \newcommand{\leg}[7]{%
    \begin{scope}[opacity=#1, transparency group]
      \draw[link, line width=5pt] ({#2-0.26}, #3) -- ({#2+0.26}, #3);
      \draw[link] (#2, #3) -- (#4, #5) -- (#6, #7);
      \draw[joint] (#2, #3) circle (0.1);
      \draw[joint] (#4, #5) circle (0.085);
      \fill[inkC] (#6, #7) circle (0.2);
    \end{scope}}
  \def\ya{1.72}\def\yb{1.34}\def\yc{0.96}\def\yd{0.58}
  \def\tl{3.42}\def\te{4.1}\def\tr{4.62}

  \draw[card] (0, 0.1) rectangle (5.04, 6.85);
  \draw[card] (5.7, 0.1) rectangle (11.9, 6.85);
  \draw[card] (12.56, 0.1) rectangle (17.6, 6.85);
  \node[badge] at (0.42, 6.5) {1};
  \node[head] at (0.72, 6.4) {Physics Simulator};
  \node[sub] at (0.72, 6.06) {Given at every physics step};
  \node[badge] at (6.12, 6.5) {2};
  \node[head] at (6.42, 6.4) {Hybrid View of Contact};
  \node[sub] at (6.42, 6.06) {Event time depends on policy $\theta$};
  \node[badge] at (12.98, 6.5) {3};
  \node[head] at (13.28, 6.4) {Contact-Aware MBRL};
  \node[sub] at (13.28, 6.06) {Simulator as differentiable model};
  \draw[connector] (12.04, 3.475) -- (12.42, 3.475);
  \node[quiet, rotate=90, anchor=west, inner sep=0pt] at (12.23, 3.72) {Correct};
  \foreach \y in {\ya, \yb, \yc, \yd} \draw[rowarrow] (5.14, \y) -- (5.6, \y);

  \fill[edgeC] (0.2, 2.5) rectangle (4.84, 2.87);
  \draw[mutedC, line width=0.7pt] (0.2, 2.87) -- (4.84, 2.87);
  \begin{scope}[shift={(2.55, 2.87)}, scale=1.15, shift={(-2.8, -2.5)}]
    \leg{0.2}{1.45}{4.62}{2.383}{4.139}{1.55}{3.5}
    \leg{0.42}{2.55}{4.5}{3.391}{3.872}{2.75}{3.04}
    \leg{1}{3.65}{4.48}{4.329}{3.679}{3.95}{2.7}
    \draw[{Bar[width=4pt]}-{Bar[width=4pt]}, inkC, line width=0.6pt] (2.75, 2.5) -- (2.75, 2.84);
    \node[anchor=east] at (2.66, 2.67) {Contact gap};
    \draw[->, warmC, line width=1.5pt] (3.95, 2.5) -- (3.95, 3.42);
  \end{scope}
  \node[anchor=base east, text=warmC] at (4.72, 2.58) {Contact force};
  \draw[inset] (0.2, 0.3) rectangle (4.84, 2.39);
  \node[anchor=west, key, quiet] at (0.36, 2.13) {Given by the simulator};
  \draw[mutedC, line width=0.5pt, dash pattern=on 1.2pt off 1.5pt] (\te, {\ya+0.17}) -- (\te, {\yd-0.15});
  \node[anchor=base west] at (0.36, {\ya-0.065}) {Contact gap};
  \draw[warmC, line width=0.5pt] (\tl, {\ya-0.05}) -- (\tr, {\ya-0.05});
  \draw[inkC, line width=0.9pt] (\tl, {\ya+0.12}) -- (\te, {\ya-0.05}) .. controls ({\te+0.16}, {\ya-0.09}) and ({\te+0.3}, {\ya-0.11}) .. (\tr, {\ya-0.11});
  \node[anchor=base west] at (0.36, {\yb-0.065}) {Contact force};
  \draw[warmC, line width=1pt] (\tl, {\yb-0.09}) -- (\te, {\yb-0.09}) -- (\te, {\yb+0.09}) -- (\tr, {\yb+0.09});
  \node[anchor=base west] at (0.36, {\yc-0.065}) {State \textcolor{mutedC}{$x$ (position, velocity)}};
  \draw[inkC, line width=0.9pt, line join=round] (\tl, {\yc+0.1}) -- (\te, {\yc-0.07}) -- (\tr, {\yc+0.03});
  \node[anchor=base west] at (0.36, {\yd-0.065}) {Acceleration};
  \draw[inkC, line width=1pt] (\tl, {\yd-0.09}) -- (\te, {\yd-0.09}) -- (\te, {\yd+0.09}) -- (\tr, {\yd+0.09});

  \begin{scope}
    \clip[rounded corners=3pt] (5.9, 2.62) rectangle (11.7, 5.9);
    \fill[white] (5.9, 2.62) rectangle (11.7, 5.9);
    \fill[warmC!9] (5.9, 2.62) rectangle (11.7, 3.87);
    \fill[tealC!14] (9.199, 2.62) rectangle (9.984, 5.12);
    \draw[warmC, line width=1pt] (5.9, 3.87) -- (11.7, 3.87);
    \draw[mutedC, line width=0.6pt, dash pattern=on 1.2pt off 1.5pt] (9.199, 3.87) -- (9.199, 2.8);
    \draw[mutedC, line width=1pt, dash pattern=on 3pt off 2pt] plot[domain=0:0.6, samples=10] ({6.25+2.05*(0.3+\x)}, {3.87+1.4*(0.87375-0.625*\x+0.125*\x*\x)});
    \draw[mutedC, line width=1pt, dash pattern=on 3pt off 2pt] plot[domain=0:0.9213, samples=12] ({6.25+2.05*(0.9+\x)}, {3.87+1.4*(0.54375-0.475*\x-0.125*\x*\x)});
    \draw[->, mutedC, line width=1pt, dash pattern=on 3pt off 2pt] plot[domain=0:0.78, samples=20] ({6.25+2.05*(1.8213+\x)}, {3.87+1.4*(-0.7053*\x+0.55*\x*\x)});
    \draw[inkC, line width=1.3pt] plot[domain=0:1.4385, samples=20] ({6.25+2.05*\x}, {3.87+1.4*(1.05-0.55*\x-0.125*\x*\x)});
    \draw[->, inkC, line width=1.3pt] plot[domain=0:1.15, samples=24] ({6.25+2.05*(1.4385+\x)}, {3.87+1.4*(-0.9096*\x+0.55*\x*\x)});
    \draw[inkC, line width=0.9pt, fill=white] (9.199, 3.87) circle (2.2pt);
    \draw[mutedC, line width=0.9pt, fill=white] (9.984, 3.87) circle (2.2pt);
  \end{scope}
  \draw[edgeC, line width=0.6pt, rounded corners=3pt] (5.9, 2.62) rectangle (11.7, 5.9);
  \draw[<->, tealC, line width=0.9pt] (9.199, 5.12) -- (9.984, 5.12);
  \node[anchor=south, text=tealC, align=center] at (9.59, 5.17) {\textbf{Shifted event time $\boldsymbol{\delta\tau}$}\\one in stance, one still in swing};
  \node[anchor=north west, quiet] at (5.98, 5.84) {Contact gap};
  \node at (7.3, 4.66) {$\theta$};
  \node[anchor=south west] at (8.15, 4.78) {$\theta + \delta\theta$};
  \node[anchor=south west, quiet] at (6.35, 3.91) {Swing};
  \node[anchor=north west, text=warmC] at (6.35, 3.83) {Stance};
  \node[anchor=south east, text=warmC] at (11.6, 3.91) {gap = 0};
  \node[anchor=north east, key] at (9.1, 3.79) {Hybrid event};
  \node[anchor=east, quiet, align=right] at (9.12, 3.02) {automatic differentiation\\holds this fixed};
  \node[anchor=base east, quiet] at (11.55, 2.77) {Time};
  \draw[inset] (5.9, 0.3) rectangle (11.7, 2.39);
  \node[anchor=west, key, quiet] at (6.06, 2.13) {Interpreted as a hybrid model};
  \node[anchor=base west] at (6.06, {\ya-0.065}) {Guard \textcolor{mutedC}{(contact gap = 0)}};
  \node[anchor=base west] at (6.06, {\yb-0.065}) {Mode \textcolor{mutedC}{(in contact or not)}};
  \node[anchor=base west] at (6.06, {\yc-0.065}) {Reset \textcolor{mutedC}{(none, the state is continuous)}};
  \node[anchor=base west] at (6.06, {\yd-0.065}) {Dynamics \textcolor{mutedC}{before and after}};

  \begin{scope}[box/.append style={minimum height=0.5cm}]
    \node[box, minimum width=0.95cm] (st) at (13.75, 5.4) {State $x$};
    \node[box, minimum width=1.2cm] (pi) at (15.3, 5.4) {Policy $\pi_\theta$};
    \node[box, minimum width=0.75cm, align=center] (ret) at (16.88, 4.05) {Return\\$J_H$};
    \node[box, minimum width=0.75cm] (crit) at (16.88, 3.0) {Critic};
  \end{scope}
  \fill[white, rounded corners=2.5pt] (13.275, 3.65) rectangle (15.35, 4.45);
  \begin{scope}
    \clip[rounded corners=2.5pt] (13.275, 3.65) rectangle (15.35, 4.45);
    \fill[tealC] (13.275, 3.65) rectangle (15.35, 3.97);
  \end{scope}
  \draw[inkC, line width=0.7pt, rounded corners=2.5pt] (13.275, 3.65) rectangle (15.35, 4.45);
  \node at (14.3125, 4.21) {Simulator};
  \node[text=white] at (14.3125, 3.81) {$\Xi$-correction};
  \draw[fwd] (st.east) -- (pi.west);
  \draw[fwd] (st.south) -- (st.south |- 0, 4.45);
  \draw[fwd] (15.25, 5.15) -- (15.25, 4.45);
  \node[anchor=west, quiet] at (15.33, 4.8) {Control};
  \draw[fwd, rounded corners=2pt] (13.275, 4.21) -- (12.95, 4.21) -- (12.95, 5.4) -- (st.west);
  \node[anchor=east, quiet, align=right] at (13.68, 4.8) {Next\\state};
  \draw[fwd] (15.35, 4.21) -- (ret.west |- 0, 4.21);
  \node[anchor=south, quiet] at (15.865, 4.24) {Reward};
  \draw[fwd, rounded corners=2pt] (14.3125, 3.65) |- ([yshift=-2pt]crit.west);
  \node[anchor=north, quiet] at (15.6, 2.88) {After $H$ steps};
  \draw[fwd] ([xshift=-3pt]crit.north) -- ([xshift=-3pt]ret.south);
  \draw[bwd] ([xshift=3pt]ret.south) -- ([xshift=3pt]crit.north);
  \draw[bwd, rounded corners=2pt] ([yshift=3pt]crit.west) -| (14.48, 3.65);
  \draw[bwd] (ret.west |- 0, 3.81) -- (15.35, 3.81);
  \draw[bwd] (14.85, 4.45) -- (14.85, 5.15);
  \node[anchor=east, quiet] at (14.78, 4.65) {$\nabla_\theta J_H$};
  \node[anchor=north west, quiet] at (14.6, 3.6) {Backward};
  \draw[inset] (12.76, 0.3) rectangle (17.4, 2.39);
  \node[anchor=west, key, quiet] at (12.92, 2.13) {Corrected in the backward pass};
  \draw[warmC, line width=0.6pt, dash pattern=on 1.2pt off 1.5pt] (15.75, 1.6) -- (15.75, 1.08);
  \node[anchor=south, text=warmC] at (15.75, 1.6) {Contact step};
  \foreach \y/\l in {1.36/Standard, 0.92/Corrected} {
    \node[anchor=base west] at (12.92, {\y-0.065}) {\l};
    \draw[bwd] (17.3, \y) -- (14.16, \y);
    \foreach \x in {14.55, 15.13, 16.37, 16.95} \node[jac] at (\x, \y) {$\partial$};
  }
  \node[jac, draw=tealC, fill=tealC, text=white] at (15.75, 0.92) {$\Xi$};
  \node[anchor=west, quiet] at (12.92, 0.52) {$\partial$ = Jacobian of one physics step};
\end{tikzpicture}

%% file: draft/intro.tex
\section{Introduction}
\label{sec:intro}

Reinforcement learning (RL) has become a standard way for robots to acquire locomotion and manipulation skills, by trial and error in GPU-parallel simulation~\cite{zakka2025mujoco}.
Model-free methods learn from samples and assume nothing about the dynamics, but their estimates of the policy gradient are noisy, so they need many samples to converge~\cite{schulman2017proximal, haarnoja2018soft}.
Model-based RL (MBRL) uses a model of the dynamics to get more out of each interaction.
The model can generate data or plan, or the return can be differentiated through it, which gives a first-order estimate of the policy gradient.
That model can be learned, or it can be realized by the simulator itself, since the simulators used for training are increasingly differentiable~\cite{xu2022accelerated, hu2020difftaichi, zakka2025mujoco}.

The most direct first-order method is backpropagation through time (BPTT), which differentiates the return of a rollout with respect to the policy parameters through every step of the model.
For smooth dynamics this gradient has far lower variance than a model-free estimate~\cite{suh2022differentiable}.
Over a long rollout, however, it is a long product of per-step Jacobians, which explodes and makes the optimization landscape chaotic~\cite{suh2022differentiable}.
Recent methods therefore shorten the product.
Short-horizon actor-critic (SHAC) differentiates short windows of a rollout and leaves the rest of the return to a learned critic~\cite{xu2022accelerated}, and adaptive-horizon
actor-critic (AHAC) shortens the window when contact makes the dynamics in it stiff~\cite{georgiev2024adaptive}.
Neither corrects the derivative at the contact transitions themselves.

Yet it is just at these transitions that automatic differentiation leaves the gradient incomplete.
A robot's dynamics switch whenever a contact engages or releases~\cite{johnson2016hybrid}, and a soft-contact simulator such as MuJoCo~\cite{todorov2012mujoco} softens this switch but does not remove it.
In MuJoCo the state stays continuous, but the force of an engaging contact steps from zero to a finite value, so the vector field jumps~\cite{mujocodocs} (Fig.~\ref{fig:model}, panel 1).
The moment the jump occurs depends on the controls before it, so a slightly different policy makes the contact engage a little earlier or later (Fig.~\ref{fig:model}, panel 2).
The robot then spends a different amount of time on each side of the jump.
A leg that hits the ground slightly earlier, for example, spends less time in the air and more on the ground.
This difference enters the derivative at first order, as a \emph{timing term}~\cite{hiskens2002trajectory, burden2016event, kong2024saltation}.
Standard automatic differentiation misses it, because it holds the contact time fixed even as the policy changes.
Existing remedies either smooth the contact model or its gradient~\cite{suh2022bundled}, which gives the gradient of smoothed dynamics,
or compute the precise time of impact inside a physics step~\cite{hu2020difftaichi}, which changes the forward simulation.

Hybrid systems theory, the study of dynamics that switch between smooth modes at events like these, provides a first-order correction for the missing timing term.
This correction is the \emph{saltation matrix}. It maps a perturbation of the state just before a transition to the perturbation just after it, timing term included~\cite{aizerman1958determination, leine2004dynamics, hiskens2002trajectory, kong2024saltation}.
The saltation matrix is an established tool in trajectory optimization, model predictive control and state estimation~\cite{kong2021ilqr, kong2023hilqr, katayama2024robustifying, rijnen2019motion, kong2021salted}, but, to our knowledge, it has not been used to learn policies.
Recently, this correction has been extended from one transition to any number of them, which gives the derivative of a rollout's final state with respect to its controls in closed form, and it has been applied in MuJoCo, whose soft contacts it treats as transitions~\cite{smilovich2026empowerment}.
This is a component of the derivative that backpropagation through time needs, with the timing shift of every transition accounted for.
Two things are still missing before it can be used to train a policy on a robot.
The result of~\cite{smilovich2026empowerment} is open loop, with controls fixed in advance, whereas a policy needs to compute each control afresh from the current state.
And it assumes that each transition is crossed cleanly, whereas the feet of a robot in training can graze the ground or rest on it.

We address both here, and make four contributions.
\begin{itemize}
    \item \textbf{A saltation-corrected policy gradient}, which carries the open-loop correction through a closed-loop policy.
    \item \textbf{A regularized correction in MuJoCo MJX}, which stays finite at grazing contacts, is not repeated at resting contacts, and is applied in the backward pass only.
    \item \textbf{Evidence on two commercial legged robots}, the Unitree Go1 and G1, where the corrected gradient trains better or more reliable policies than the standard one and is level with PPO trained on many times the samples.
    \item \textbf{Ablations}, which show that the correction requires this regularization to train reliably.
\end{itemize}

%% file: draft/background.tex
\section{Background}
\label{sec:background}
\begin{table}[t]
\centering
\caption{Notation.}
\label{tab:notation}
\footnotesize
\setlength{\tabcolsep}{4pt}
\begin{tabular}{@{}l p{0.70\columnwidth}@{}}
\toprule
$x_k, u_k, r_k$ & state, control, and reward at control step $k$ \\
$\pi_\theta$, $V_\psi$ & policy with parameters $\theta$, critic with parameters $\psi$ \\
$J_H$, $H$, $\gamma$ & objective, window length in control steps, and discount \\
$\partial_y h$ & Jacobian of a function $h$ with respect to $y$ \\
$g, R, \tau$ & guard, reset, and transition time \\
$\dot{g}^-, \ddot{g}^-$ & guard rate and guard acceleration before a transition \\
$x^-, x^+$, $f^-, f^+$ & state and vector field just before and after a transition \\
$\delta x, \delta u, \delta\theta, \delta\tau$ & first-order perturbations \\
$\Xi$, $\Xi_\epsilon$ & saltation matrix, without/with bounded guard rate $\dot{g}_\epsilon^-$ \\
$p$, $\Phi_j$, $\Gamma_j$ & transition count, flow and control Jacobians of arc $j$ \\
$A_k, B_k, \bar A_k$ & state, control, closed-loop Jacobians of control step $k$ \\
$\Delta t$, $\alpha$ & physics step, and the fraction of it before a transition \\
$\Phi_{\mathrm{step}}$, $\Phi^-, \Phi^+$ & state Jacobian of a physics step, and of its two parts \\
$c$, $\epsilon$ & hysteresis clearance, guard change that bounds the rate \\
\bottomrule
\end{tabular}
\end{table}

\subsection{Backpropagation Through a Differentiable Simulator}
\label{sec:bg_bptt}
A policy $\pi_\theta$ acts on a model in control steps $x_{k+1} = F(x_k, u_k)$, with control $u_k = \pi_\theta(x_k)$ and reward $r_k = r(x_k, u_k)$.
Here the model $F$ is a differentiable simulator, and one control step consists of several physics steps over which the control is held constant.
Table~\ref{tab:notation} collects the notation.
First-order methods improve the policy by differentiating the return of a rollout with respect to the policy parameters $\theta$ through every step of the model~\cite{xu2022accelerated}.
SHAC maximizes the return of a window of $H$ control steps plus the value that a critic $V_\psi$ gives the state that ends it,
\begin{equation}
\label{eq:window}
    J_H(\theta) \;=\; \mathbb{E}\Bigl[\,\sum_{k=0}^{H-1} \gamma^{k} r_k \;+\; \gamma^{H}\, V_\psi(x_H)\Bigr],
\end{equation}
with the expectation over the window's start state $x_0$ and the policy's action noise.
The policy gradient $\nabla_\theta J_H$ is computed by backpropagation through the window, in which the simulator carries the gradient from the next state back to the current state and control~\cite{xu2022accelerated},
\begin{equation}
\label{eq:backward}
    \frac{\partial J_H}{\partial x_k} \;=\; \frac{\partial J_H}{\partial x_{k+1}}\,\frac{\partial F}{\partial x_k}, \qquad
    \frac{\partial J_H}{\partial u_k} \;=\; \frac{\partial J_H}{\partial x_{k+1}}\,\frac{\partial F}{\partial u_k}.
\end{equation}
The rewards and the policy add their own terms to these gradients, but the dynamics enter only through the two Jacobians of the step, which we name $A_k = \partial F / \partial x_k$ and $B_k = \partial F / \partial u_k$.
Over a window the gradient is therefore a product of these Jacobians, which makes a long window unreliable~\cite{suh2022differentiable} and is why $H$ is kept short.

\subsection{Hybrid Dynamical Systems}
\label{sec:bg_hybrid}
A \emph{hybrid dynamical system} models motion that evolves smoothly within discrete \emph{modes} and switches between them at \emph{transitions}~\cite{johnson2016hybrid}.
For example, a foot moving toward the ground evolves under flight dynamics in the air and under stance dynamics once it touches down.
Formally, within a mode $I$, the state $x$ follows a smooth vector field $\dot{x} = f_I(x, u)$.
A transition to the next mode $J$ occurs at the \emph{transition time} $\tau$ when the state hits a \emph{guard} surface $g(t, x) = 0$ (e.g., the foot-ground gap closes).
At $\tau$, a \emph{reset map} $R$ takes the pre-transition state $x^-$ to the post-transition state $x^+ = R(\tau, x^-)$, after which the system evolves under $f_J$.
Throughout, minus and plus superscripts denote limits just before and just after $\tau$ (e.g., $f^- = f_I(x^-, u)$ and $f^+ = f_J(x^+, u)$).

In rigid-body contact models, impact causes an instantaneous velocity jump, so the reset map $R$ is nontrivial~\cite{johnson2016hybrid, kong2024saltation}.
In soft-contact simulators such as MuJoCo~\cite{todorov2012mujoco}, the state remains continuous across contact ($R(\tau, x) = x$, so $x^+ = x^-$), and only the vector field switches discontinuously as contact forces turn on~\cite{mujocodocs, smilovich2026empowerment} (Fig.~\ref{fig:model}).

\subsection{Perturbations Across Transitions}
\label{sec:bg_saltation}
The transition time $\tau$ is defined implicitly by the guard $g(\tau, x^-) = 0$.
A state perturbation $\delta x^-$ at $\tau$ therefore shifts the crossing time to first order by (Fig.~\ref{fig:model}, panel~2)
\begin{equation}
\label{eq:shift}
    \delta\tau \;=\; -\,\frac{\partial_x g^-\,\delta x^-}{\dot{g}^-}, \qquad \dot{g}^- \;=\; \partial_t g^- + \partial_x g^-\, f^-,
\end{equation}
where $\dot{g}^-$ is the \emph{guard rate} along the flow.
Between $\tau$ and $\tau + \delta\tau$, the perturbed trajectory evolves under the other mode's vector field, producing a first-order state change.
Standard automatic differentiation through a simulator captures only the reset map, yielding $\partial_x R^-$. This is equivalent to treating the transition time as fixed and misses the timing effect.
The \emph{saltation matrix} captures both effects~\cite{aizerman1958determination, leine2004dynamics, hiskens2002trajectory, kong2024saltation},
\begin{equation}
\label{eq:saltation_bg}
    \Xi \;=\; \partial_x R^- \;+\; \frac{\bigl(f^+ - \partial_t R^- - \partial_x R^-\, f^-\bigr)\, \partial_x g^-}{\dot{g}^-},
\end{equation}
mapping pre- to post-transition perturbations via $\delta x^+ = \Xi\, \delta x^-$.
Its second term, the \emph{timing term}, accounts for $\delta\tau$.
This expression assumes transversal crossings ($\dot{g}^- \neq 0$) of one guard at a time.
At grazing contacts ($\dot{g}^- \to 0$), $\Xi$ diverges~\cite{kong2024saltation}, and it does not handle multiple simultaneous contacts, which require a more general formulation~\cite{burden2016event}.

\begin{lemma}[Trajectory Jacobian Across Transitions~\precite{Lemma~1}]
\label{lem:k-transitions}
Consider a hybrid trajectory on $[t_0, T]$ from a fixed initial state under control $u$, crossing $p$ guards transversally and one at a time at $t_0 = \tau_0 < \tau_1 < \cdots < \tau_p < \tau_{p+1} = T$.
On each smooth arc $j \in \{1, \dots, p+1\}$ over $[\tau_{j-1}, \tau_j]$, let $\Phi_j$ and $\Gamma_j$ be the derivatives of the arc's end state with respect to its start state and $u$ (holding end times fixed), and let $\Xi_j$ be the saltation matrix at $\tau_j$.
Then
\begin{equation}
\label{eq:K-transitions}
    \frac{\partial x(T)}{\partial u} \;=\; \sum_{j=1}^{p+1} \left(\prod_{l=j}^{p} \bigl[\Phi_{l+1}\,\Xi_l\bigr]\right) \Gamma_j,
\end{equation}
where the product is ordered with larger indices on the left and equals $I$ for $j = p+1$.
\end{lemma}

In discrete time, $\Phi_j$ and $\Gamma_j$ are products of the step Jacobians $A_k$ and $B_k$ along arc $j$, so \eqref{eq:K-transitions} inserts $\Xi_j$ into the BPTT product of Section~\ref{sec:bg_bptt} at each transition.
Standard automatic differentiation replaces each $\Xi_j$ with $\partial_x R^-$, compounding the omitted timing error through all subsequent factors.

%% file: draft/method.tex
\section{Method}
\label{sec:method}

\subsection{Closed-Loop Policy Gradients Across Transitions}
\label{sec:method_theory}
Under a state-feedback policy $u_k = \pi_\theta(x_k)$, perturbing the policy parameters by $\delta\theta$ perturbs the controls, which perturbs the trajectory and shifts when it hits each guard (Fig.~\ref{fig:model}, panel~2).
Because the policy operates under sample-and-hold, it reads $x_k$ at the start of control step $k$ and holds $u_k$ fixed across all physics steps within that control step.
Each control step $x_{k+1} = F(x_k, u_k)$ is therefore open-loop inside, and feedback enters only at the boundaries between control steps.

Whenever the trajectory reaches a guard $g(\tau, x^-) = 0$ inside a control step, the accumulated state perturbation $\delta x^- = \partial_\theta x^-\,\delta\theta$ shifts the transition time according to~\eqref{eq:shift},
\begin{equation}
\label{eq:dtau_theta}
    \delta\tau \;=\; -\,\frac{\partial_x g^-}{\dot{g}^-}\,\partial_\theta x^-\,\delta\theta.
\end{equation}
Over the shifted interval between $\tau$ and $\tau + \delta\tau$, the perturbed trajectory is in a different mode than the nominal one and evolves under that mode's vector field, so the post-transition perturbation is $\delta x^+ = \Xi\,\delta x^-$ with $\Xi$ given by~\eqref{eq:saltation_bg}.
Because $\Xi$ maps any state perturbation across a transition regardless of its cause, it is inserted at every transition inside both step Jacobians of the open-loop control step, in $B_k$ by Lemma~\ref{lem:k-transitions} and in $A_k$ by the same argument applied to a perturbation of the start state.
The only change from the open loop is that $u_k$ is no longer fixed in advance but depends on $x_k$ through the policy.
Closing the loop at the step boundary, the control and state perturbations therefore propagate across control step $k$ as
\begin{align}
\label{eq:du_closed}
    \delta u_k &\;=\; \partial_x \pi_\theta(x_k)\,\delta x_k \;+\; \partial_\theta \pi_\theta(x_k)\,\delta\theta, \\
\label{eq:dx_closed}
    \delta x_{k+1} &\;=\; \bar{A}_k\,\delta x_k \;+\; B_k\,\partial_\theta \pi_\theta(x_k)\,\delta\theta,
\end{align}
where $\bar{A}_k = A_k + B_k\,\partial_x \pi_\theta(x_k)$ is the closed-loop Jacobian of control step $k$.
Through the feedback term in $\bar{A}_k$, a transition-time shift in one step alters all subsequent controls and couples transition shifts across the entire rollout.

For any differentiable rollout objective $J(\theta)$, accounting for these shifts in $\nabla_\theta J(\theta)$ requires only a local change to backpropagation at each transition.
The gradient with respect to the state is multiplied by the saltation matrix rather than the reset Jacobian alone,
\begin{equation}
\label{eq:adjoint_saltation}
    \frac{\partial J}{\partial x^-} \;=\; \frac{\partial J}{\partial x^+}\,\Xi.
\end{equation}
Because this correction lives entirely inside the simulator's derivative, it applies in principle to any first-order method that differentiates through a simulator, including standard BPTT, SHAC~\cite{xu2022accelerated}, and AHAC~\cite{georgiev2024adaptive}, without modifying the policy, reward, or critic updates.

\subsection{Grazing and Contact Chatter}
\label{sec:method_regularization}
Two common situations break the correction.
A contact \emph{grazes} when its trajectory is parallel or almost parallel to the guard surface where it meets it.
The guard rate $\dot{g}^-$, the denominator of~\eqref{eq:saltation_bg}, then approaches zero and $\Xi$ diverges.
In contact \emph{chatter}, a contact that persists, such as the stance foot of a running robot, loses its force for one physics step and regains it in the next.
The simulation then shows a release and a new engagement although the foot never left the ground, and each such engagement would undergo a transition correction.

\lead{Grazing contacts}
The divergence at a graze is a known limitation of the saltation matrix~\cite{kong2024saltation, smilovich2026empowerment}.
Dividing a guard perturbation by $\dot{g}^-$ gives its shift in crossing time only to first order, which fails near a graze, where the guard's acceleration $\ddot{g}^-$ dominates. Dividing by the mean rate over a guard change of $\epsilon$ gives the shift for a perturbation of that size.
For a closing gap ($\dot{g}^- \le 0$), we replace $\dot{g}^-$ with a \emph{bounded guard rate} $\dot{g}_{\epsilon}^-$, defined as the guard's mean rate over the time it takes to change by $\epsilon > 0$, starting at rate $\dot{g}^-$ under its unconstrained acceleration $\ddot{g}^-$ (the guard acceleration without the new contact force),
\begin{equation}
\label{eq:bounded_rate}
    \dot{g}_{\epsilon}^- \;=\; -\,\tfrac{1}{2}\Bigl(|\dot{g}^-| + \sqrt{(\dot{g}^-)^2 + 2\,|\ddot{g}^-|\,\epsilon}\Bigr),
\end{equation}
giving the regularized saltation matrix
\begin{equation}
\label{eq:saltation_reg}
    \Xi_{\epsilon} \;=\; \partial_x R^- \;+\; \frac{\bigl(f^+ - \partial_t R^- - \partial_x R^-\, f^-\bigr)\, \partial_x g^-}{\dot{g}_{\epsilon}^-}.
\end{equation}
This has two clean limits.
For non-grazing impacts where $(\dot{g}^-)^2 \gg 2\,|\ddot{g}^-|\,\epsilon$, we have $\dot{g}_{\epsilon}^- \to \dot{g}^-$ and $\Xi_{\epsilon}$ converges to the exact saltation matrix~\eqref{eq:saltation_bg}.
At an exact graze ($\dot{g}^- \to 0$), the negative sign preserves the closing direction and the denominator stays bounded at $|\dot{g}_{\epsilon}^-| \to \sqrt{|\ddot{g}^-|\,\epsilon / 2}$, keeping $\Xi_{\epsilon}$ finite.

\lead{Contact chatter}
Following standard practice in hybrid contact detection~\cite{carloni2007hybrid} and Zeno regularization~\cite{johansson1999regularization}, we apply hysteresis to the guard.
An engagement is corrected only if, since the contact last released, the guard value $g$ has exceeded a clearance $c$, so a chattering contact is corrected only once.

\subsection{Simulator Integration}
\label{sec:method_mjx}
In a soft-contact simulator such as MuJoCo MJX~\cite{todorov2012mujoco}, the state is continuous across contact ($R(\tau, x) = x$) and kinematic guards are time-invariant ($\partial_t g = 0$).
Equation~\eqref{eq:saltation_reg} therefore reduces to
\begin{equation}
\label{eq:saltation_soft}
    \Xi_{\epsilon} \;=\; I \;+\; \frac{\bigl(f^+ - f^-\bigr)\,\partial_x g^-}{\dot{g}_{\epsilon}^-},
\end{equation}
the identity retained by standard automatic differentiation plus a rank-one timing correction driven by the vector-field jump (Fig.~\ref{fig:model}).

Modes are determined implicitly from the active contacts rather than enumerated explicitly, and every term in~\eqref{eq:saltation_soft} is read directly from physical quantities the simulator already computes (Table~\ref{tab:mjx_map}).

\begin{table}[t]
\centering
\caption{Extracting hybrid elements from MuJoCo MJX.}
\label{tab:mjx_map}
\footnotesize
\setlength{\tabcolsep}{4pt}
\begin{tabular}{@{}l p{0.62\columnwidth}@{}}
\toprule
Hybrid element & Soft-contact quantity in MJX \\
\midrule
Mode transition & First physics step with contact force \\
Guard $g$, $\partial_x g^-$ & Collision gap and its gradient via automatic differentiation \\
Guard rate $\dot{g}^-$, $\ddot{g}^-$ & Gap rate and acceleration before the new contact force \\
Jump $f^+ - f^-$ & Acceleration jump from the new force \\
Crossing fraction $\alpha$ & Fraction of the physics step before crossing, estimated from the contact gap \\
\bottomrule
\end{tabular}
\end{table}

When a transition occurs inside a physics step of duration $\Delta t$, we estimate the crossing fraction $\alpha \in [0, 1]$ and split the step's state Jacobian around $\Xi_{\epsilon}$,
\begin{equation}
\label{eq:step_split}
    \Phi_{\mathrm{step}} \;=\; \Phi^+\bigl((1-\alpha)\Delta t\bigr)\,\Xi_{\epsilon}\,\Phi^-(\alpha\Delta t),
\end{equation}
where $\Phi^-(\alpha\Delta t)$ and $\Phi^+((1-\alpha)\Delta t)$ are the smooth state Jacobians over the pre- and post-transition portions of the step.
Reading right to left, a perturbation evolves under the pre-transition dynamics up to the guard, crosses via $\Xi_{\epsilon}$, and finishes the step under the post-transition dynamics.

Because this correction enters only through the step derivative~\eqref{eq:step_split}, it operates strictly in the backward pass without altering the forward physics.
For any given policy, the forward rollout is identical to standard MJX, so any difference during training comes solely from the gradient.

%% file: draft/experiments.tex
\section{Experiments}
\label{sec:experiments}
\input{draft/fig_robots}
We test whether SHAC trains better policies with the saltation-corrected gradient than with the standard gradient, and whether this gain depends on the regularization of Section~\ref{sec:method_regularization}.
We use two legged robots (Fig.~\ref{fig:robots}), and the results are in Tables~\ref{tab:results} and~\ref{tab:timed}.

\lead{Robots and task}
Both robots are MuJoCo Playground's models~\cite{zakka2025mujoco} in MJX, with a physics step of $2$\,ms and a control step of $10$\,ms.
The Go1's spherical feet each strike the ground at a single contact.
The G1's flat box feet touch down at up to four corners each.
Each corner is a contact of its own, and corners that engage within one physics step are corrected in the order they cross.
The task on both is to run forward.
The reward is the forward velocity plus upright, heading and height terms, and an episode lasts $10$\,s.

\begin{table}[t]
\centering
\caption{Mean final return and failed SHAC runs. A run failed if it ends below half the median return of SHAC on its robot.}
\label{tab:results}
\footnotesize
\setlength{\tabcolsep}{3pt}
\begin{tabular}{@{}l r r c c@{}}
\toprule
 & \multicolumn{2}{c}{Return} & \multicolumn{2}{c}{Failed} \\
\cmidrule(lr){2-3}\cmidrule(l){4-5}
Method & Go1 & G1 & Go1 & G1 \\
\midrule
\input{figures/table_results.tex} 
\bottomrule
\end{tabular}
\end{table}

\begin{table}[t]
\centering
\caption{Whole training runs, each method at its own number of simulation steps. Hours include compilation. Returns are means over the first \ntimed{} seeds, run alone on an H100 GPU. Bold is the highest per robot.}
\label{tab:timed}
\footnotesize
\setlength{\tabcolsep}{5pt}
\begin{tabular}{@{}l r c r@{}}
\toprule
Method & Steps & Hours & Return \\
\midrule
\input{figures/table_timed.tex} 
\bottomrule
\end{tabular}
\end{table}

\begin{figure}[t]
  \centering
  \includegraphics[width=\columnwidth]{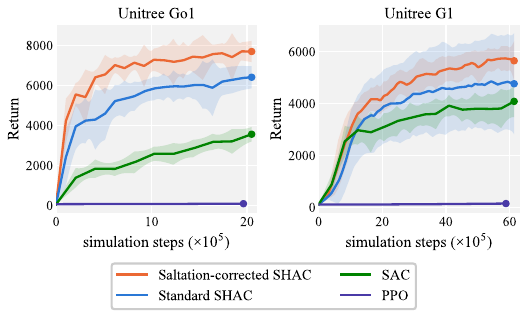}
  \caption{\textbf{Learning curves}, with SAC and PPO at SHAC's simulation steps. Lines are means over \nseeds{} seeds, bands one standard deviation.}
  \label{fig:curves}
\end{figure}

\subsection{Learning With the Corrected Gradient}
\label{sec:exp:learning}
\lead{Setup}
We train a policy on each robot with the SHAC algorithm~\cite{xu2022accelerated}, once with each gradient.
\emph{Saltation-corrected SHAC} backpropagates through~\eqref{eq:step_split} at contact engagements, with $c = 5$\,mm and $\epsilon = 1$\,mm on both robots, and \emph{standard SHAC} uses automatic differentiation alone.
The two share everything else, including a budget of $2048$ simulation steps per iteration, counted as control steps over all parallel environments, with a window of $H = 16$ for $1000$ iterations on the Go1 and $H = 32$ for $3000$ on the G1.
PPO~\cite{schulman2017proximal} and SAC~\cite{haarnoja2018soft} are the model-free references, and their first \ntimed{} seeds train on for longer (Table~\ref{tab:timed}).
Preliminary grid sweeps with five seeds per configuration guided these settings, crossing three learning rates with three windows for SHAC under each gradient, three rollout lengths for PPO and three numbers of updates per step for SAC.

\lead{Evaluation}
Each method is trained with \nseeds{} seeds, and a policy is scored by the return of its mean control over $256$ initial states shared by all methods.

\lead{Result}
At equal simulation steps, saltation-corrected SHAC ends above every other method on both robots (Table~\ref{tab:results}, Fig.~\ref{fig:curves}).
On the Go1 it leads standard SHAC throughout training and ends $20\%$ higher.
On the G1 it ends $19\%$ higher, and the gain is one of reliability, since five of standard SHAC's twenty runs fail and none of the corrected runs do (Fisher's exact test, $p = 0.047$), while standard SHAC's other fifteen end level with them.
With many times its simulation steps, PPO reaches about the same return on both robots, and SAC on the Go1 (Table~\ref{tab:timed}).

\begin{figure}[t]
  \centering
  \includegraphics[width=\columnwidth]{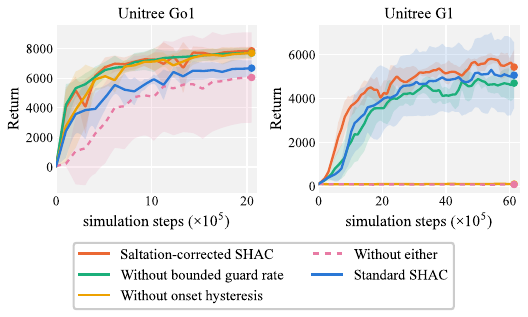}
  \caption{\textbf{Ablation of the regularization.} Lines are means over \ntimed{} seeds, bands one standard deviation.}
  \label{fig:ablation}
\end{figure}

\subsection{Ablation of the Regularization}
\label{sec:exp:ablation}
\lead{Setup}
We repeat the training of saltation-corrected SHAC without the bounded guard rate, so that $\Xi$ divides by the raw rate $\dot{g}^-$ of~\eqref{eq:saltation_bg}, without the hysteresis, so that a chattering contact is corrected each time it engages, and without both.

\lead{Evaluation}
As in Section~\ref{sec:exp:learning}, over \ntimed{} seeds.

\lead{Result}
The corrected gradient depends on its regularization, and a different remedy matters on each robot (ablation rows of Table~\ref{tab:results}, Fig.~\ref{fig:ablation}).
On the Go1 either remedy alone matches the full method, and with neither one run fails and the mean drops below standard SHAC's.
On the G1 the hysteresis is necessary, since all ten runs without it fail.
Without the bounded guard rate alone, the G1 ends below the full method and standard SHAC, with overlapping bands.

%% file: draft/fig_robots.tex
\begin{figure}[t]
  \colorlet{labC}{inkC}\colorlet{subC}{mutedC}
  \tikzset{lab/.style={font=\sffamily\small\bfseries, text=labC, inner sep=1pt},
           sub/.style={font=\sffamily\footnotesize, text=subC, inner sep=1pt},
           lead/.style={mutedC!70, line width=0.4pt}}
  \centering
  \begin{tikzpicture}
  \node[inner sep=0, anchor=south west] at (0,0) {\includegraphics[width=5.655cm]{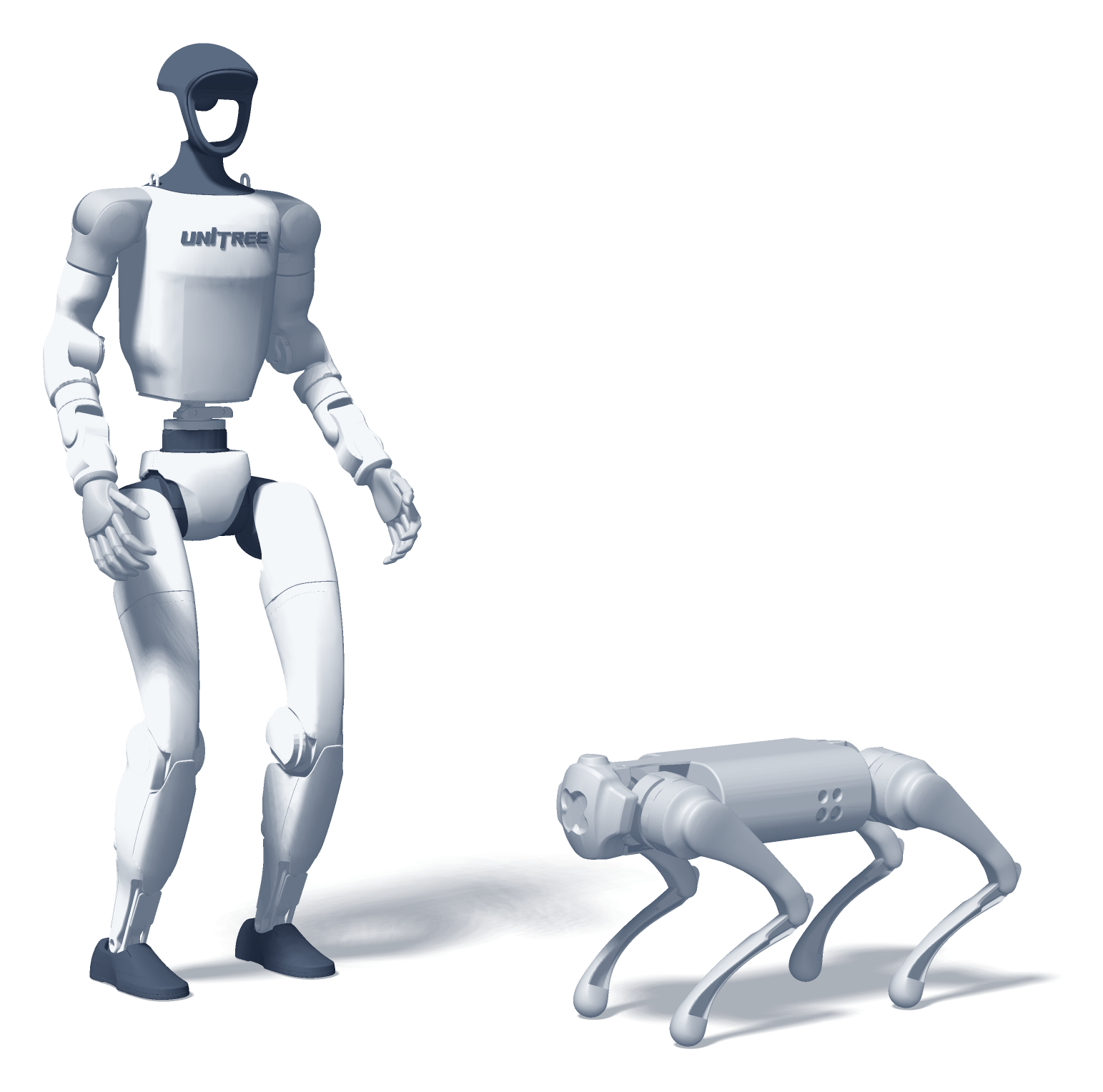}};
  \draw[lead] (2.205,4.298) -- (5.905,4.298);
  \node[lab, anchor=north west, align=left] (L) at (5.955,4.518) {Unitree G1};
  \node[sub, anchor=north west, align=left] at (L.south west) {humanoid, 29 joints};
  \draw[lead] (5.234,1.818) -- (5.484,2.268) -- (5.905,2.268);
  \node[lab, anchor=north west, align=left] (L) at (5.955,2.488) {Unitree Go1};
  \node[sub, anchor=north west, align=left] at (L.south west) {quadruped, 12 joints};
  \end{tikzpicture}
  \caption{\textbf{The two robots.} The Unitree G1 humanoid and the Unitree Go1 quadruped in MuJoCo MJX, in the standing poses their episodes start near.}
  \label{fig:robots}
\end{figure}

%% file: figures/table_results.tex
\multicolumn{5}{@{}l}{\emph{Equal simulation steps, 20 seeds}} \\
Saltation-corrected SHAC (Ours) & {\bfseries 7694} & {\bfseries 5656} & 0 & 0 \\
Standard SHAC & 6407 & 4756 & 0 & 5 \\
SAC & 3565 & 4059 &  &  \\
PPO & 90 & 141 &  &  \\
\midrule
\multicolumn{5}{@{}l}{\emph{Ablation, 5 seeds}} \\
Saltation-corrected SHAC (Ours) & {\bfseries 7852} & {\bfseries 5431} & 0 & 0 \\
\quad no bounded guard rate & 7700 & 4693 & 0 & 0 \\
\quad no hysteresis & 7705 & 94 & 0 & 5 \\
\quad neither & 6051 & 77 & 1 & 5 \\
Standard SHAC & 6671 & 5103 & 0 & 1 \\

%% file: figures/table_timed.tex
\multicolumn{4}{@{}l}{\emph{Go1}} \\
Saltation-corrected SHAC (Ours) & 2.05M & 0.34 & {\bfseries 7852} \\
Standard SHAC & 2.05M & 0.33 & 6671 \\
SAC & 16.4M & 0.81 & 7708 \\
PPO & 131M & 0.97 & 7433 \\
\midrule
\multicolumn{4}{@{}l}{\emph{G1}} \\
Saltation-corrected SHAC (Ours) & 6.14M & 2.56 & 5431 \\
Standard SHAC & 6.14M & 2.41 & 5103 \\
SAC & 20.5M & 2.81 & 4667 \\
PPO & 131M & 2.39 & {\bfseries 5865} \\

%% file: draft/conclusion.tex
\section{Conclusion}
\label{sec:conclusion}
We carried the saltation matrix through the feedback of a policy and applied it in the backward pass of MuJoCo MJX, with a bounded guard rate for grazing contacts and a hysteresis for resting ones.
The corrected gradient gave SHAC higher returns on the Go1 and no failed run on the G1, and the ablation showed that the regularization is part of the method.
The evidence is limited to two robots, one locomotion task and one first-order method in simulation.
Whether the gain carries over to manipulation and to other first-order methods such as AHAC~\cite{georgiev2024adaptive} remains open.

%% file: paper.bbl
\begin{thebibliography}{24}
\providecommand{\natexlab}[1]{#1}
\providecommand{\url}[1]{\texttt{#1}}
\expandafter\ifx\csname urlstyle\endcsname\relax
  \providecommand{\doi}[1]{doi: #1}\else
  \providecommand{\doi}{doi: \begingroup \urlstyle{rm}\Url}\fi

\bibitem[Zakka et~al.(2025)Zakka, Tabanpour, Liao, et~al.]{zakka2025mujoco}
Kevin Zakka, Baruch Tabanpour, Qiayuan Liao, et~al.
\newblock \href{https://arxiv.org/abs/2502.08844}{{MuJoCo} Playground}.
\newblock \emph{arXiv preprint arXiv:2502.08844}, 2025.

\bibitem[Schulman et~al.(2017)Schulman, Wolski, Dhariwal, Radford, and
  Klimov]{schulman2017proximal}
John Schulman, Filip Wolski, Prafulla Dhariwal, Alec Radford, and Oleg Klimov.
\newblock \href{https://arxiv.org/abs/1707.06347}{Proximal Policy Optimization
  Algorithms}.
\newblock \emph{arXiv preprint arXiv:1707.06347}, 2017.

\bibitem[Haarnoja et~al.(2018)Haarnoja, Zhou, Abbeel, and
  Levine]{haarnoja2018soft}
Tuomas Haarnoja, Aurick Zhou, Pieter Abbeel, and Sergey Levine.
\newblock \href{https://proceedings.mlr.press/v80/haarnoja18b.html}{Soft
  Actor-Critic: Off-Policy Maximum Entropy Deep Reinforcement Learning with a
  Stochastic Actor}.
\newblock In \emph{International Conference on Machine Learning (ICML)}, pages
  1861--1870, 2018.

\bibitem[Xu et~al.(2022)Xu, Makoviychuk, Narang, Ramos, Matusik, Garg, and
  Macklin]{xu2022accelerated}
Jie Xu, Viktor Makoviychuk, Yashraj Narang, Fabio Ramos, Wojciech Matusik,
  Animesh Garg, and Miles Macklin.
\newblock \href{https://openreview.net/forum?id=ZSKRQMvttc}{Accelerated Policy
  Learning with Parallel Differentiable Simulation}.
\newblock In \emph{International Conference on Learning Representations
  (ICLR)}, 2022.

\bibitem[Hu et~al.(2020)Hu, Anderson, Li, Sun, Carr, Ragan-Kelley, and
  Durand]{hu2020difftaichi}
Yuanming Hu, Luke Anderson, Tzu-Mao Li, Qi~Sun, Nathan Carr, Jonathan
  Ragan-Kelley, and Fr{\'e}do Durand.
\newblock \href{https://arxiv.org/abs/1910.00935}{{DiffTaichi}: Differentiable
  Programming for Physical Simulation}.
\newblock In \emph{International Conference on Learning Representations
  (ICLR)}, 2020.

\bibitem[Suh et~al.(2022{\natexlab{a}})Suh, Simchowitz, Zhang, and
  Tedrake]{suh2022differentiable}
Hyung~Ju Suh, Max Simchowitz, Kaiqing Zhang, and Russ Tedrake.
\newblock \href{https://proceedings.mlr.press/v162/suh22b.html}{Do
  Differentiable Simulators Give Better Policy Gradients?}
\newblock In \emph{International Conference on Machine Learning (ICML)}, pages
  20668--20696, 2022{\natexlab{a}}.

\bibitem[Georgiev et~al.(2024)Georgiev, Srinivasan, Xu, Heiden, and
  Garg]{georgiev2024adaptive}
Ignat Georgiev, Krishnan Srinivasan, Jie Xu, Eric Heiden, and Animesh Garg.
\newblock \href{https://proceedings.mlr.press/v235/georgiev24a.html}{Adaptive
  Horizon Actor-Critic for Policy Learning in Contact-Rich Differentiable
  Simulation}.
\newblock In \emph{International Conference on Machine Learning (ICML)}, pages
  15418--15437, 2024.

\bibitem[Johnson et~al.(2016)Johnson, Burden, and
  Koditschek]{johnson2016hybrid}
Aaron~M. Johnson, Samuel~A. Burden, and Daniel~E. Koditschek.
\newblock \href{https://doi.org/10.1177/0278364916639380}{A Hybrid Systems
  Model for Simple Manipulation and Self-Manipulation Systems}.
\newblock \emph{The International Journal of Robotics Research}, 35\penalty0
  (11):\penalty0 1354--1392, 2016.

\bibitem[Todorov et~al.(2012)Todorov, Erez, and Tassa]{todorov2012mujoco}
Emanuel Todorov, Tom Erez, and Yuval Tassa.
\newblock \href{https://doi.org/10.1109/IROS.2012.6386109}{{MuJoCo}: A Physics
  Engine for Model-Based Control}.
\newblock In \emph{Proceedings of the IEEE/RSJ International Conference on
  Intelligent Robots and Systems (IROS)}, pages 5026--5033, 2012.

\bibitem[{Google DeepMind}(2026)]{mujocodocs}
{Google DeepMind}.
\newblock \href{https://mujoco.readthedocs.io/en/3.12.0/}{{MuJoCo}
  Documentation, Version 3.12.0}, 2026.

\bibitem[Hiskens and Pai(2000)]{hiskens2002trajectory}
Ian~A. Hiskens and M.~Anantha Pai.
\newblock \href{https://doi.org/10.1109/81.828574}{Trajectory Sensitivity
  Analysis of Hybrid Systems}.
\newblock \emph{IEEE Transactions on Circuits and Systems I: Fundamental Theory
  and Applications}, 47\penalty0 (2):\penalty0 204--220, 2000.

\bibitem[Burden et~al.(2016)Burden, Sastry, Koditschek, and
  Revzen]{burden2016event}
Samuel~A. Burden, S.~Shankar Sastry, Daniel~E. Koditschek, and Shai Revzen.
\newblock \href{https://doi.org/10.1137/15M1016588}{Event-Selected Vector Field
  Discontinuities Yield Piecewise-Differentiable Flows}.
\newblock \emph{SIAM Journal on Applied Dynamical Systems}, 15\penalty0
  (2):\penalty0 1227--1267, 2016.

\bibitem[Kong et~al.(2024)Kong, Payne, Zhu, and Johnson]{kong2024saltation}
Nathan~J. Kong, J.~Joe Payne, James Zhu, and Aaron~M. Johnson.
\newblock \href{https://doi.org/10.1109/JPROC.2024.3440211}{Saltation Matrices:
  The Essential Tool for Linearizing Hybrid Dynamical Systems}.
\newblock \emph{Proceedings of the IEEE}, 112\penalty0 (6):\penalty0 585--608,
  2024.

\bibitem[Suh et~al.(2022{\natexlab{b}})Suh, Pang, and Tedrake]{suh2022bundled}
Hyung Ju~Terry Suh, Tao Pang, and Russ Tedrake.
\newblock \href{https://doi.org/10.1109/LRA.2022.3146931}{Bundled Gradients
  Through Contact via Randomized Smoothing}.
\newblock \emph{IEEE Robotics and Automation Letters}, 7\penalty0 (2):\penalty0
  4000--4007, 2022{\natexlab{b}}.

\bibitem[Aizerman and Gantmacher(1958)]{aizerman1958determination}
M.~A. Aizerman and F.~R. Gantmacher.
\newblock \href{https://doi.org/10.1093/qjmam/11.4.385}{Determination of
  Stability by Linear Approximation of a Periodic Solution of a System of
  Differential Equations with Discontinuous Right-Hand Sides}.
\newblock \emph{The Quarterly Journal of Mechanics and Applied Mathematics},
  11\penalty0 (4):\penalty0 385--398, 1958.

\bibitem[Leine and Nijmeijer(2004)]{leine2004dynamics}
Remco~I. Leine and Henk Nijmeijer.
\newblock \emph{\href{https://doi.org/10.1007/978-3-540-44398-8}{Dynamics and
  Bifurcations of Non-Smooth Mechanical Systems}}, volume~18 of \emph{Lecture
  Notes in Applied and Computational Mechanics}.
\newblock Springer, 2004.

\bibitem[Kong et~al.(2021{\natexlab{a}})Kong, Council, and
  Johnson]{kong2021ilqr}
Nathan~J. Kong, George Council, and Aaron~M. Johnson.
\newblock \href{https://doi.org/10.1109/CDC45484.2021.9683506}{{iLQR} for
  Piecewise-Smooth Hybrid Dynamical Systems}.
\newblock In \emph{Proceedings of the 60th IEEE Conference on Decision and
  Control (CDC)}, pages 5374--5381, 2021{\natexlab{a}}.

\bibitem[Kong et~al.(2023)Kong, Li, Council, and Johnson]{kong2023hilqr}
Nathan~J. Kong, Chuanzheng Li, George Council, and Aaron~M. Johnson.
\newblock \href{https://doi.org/10.1109/TRO.2023.3308773}{Hybrid {iLQR} Model
  Predictive Control for Contact Implicit Stabilization on Legged Robots}.
\newblock \emph{IEEE Transactions on Robotics}, 39\penalty0 (6):\penalty0
  4712--4727, 2023.

\bibitem[Katayama et~al.(2024)Katayama, Takasugi, Kaneko, Nagatsuka, and
  Kinoshita]{katayama2024robustifying}
Sotaro Katayama, Noriaki Takasugi, Mitsuhisa Kaneko, Norio Nagatsuka, and
  Masaya Kinoshita.
\newblock \href{https://doi.org/10.1109/IROS58592.2024.10801470}{Robustifying
  Model-Based Locomotion by Zero-Order Stochastic Nonlinear Model Predictive
  Control with Guard Saltation Matrix}.
\newblock In \emph{Proceedings of the IEEE/RSJ International Conference on
  Intelligent Robots and Systems (IROS)}, pages 11932--11939, 2024.

\bibitem[Rijnen et~al.(2020)Rijnen, Biemond, van~de Wouw, Saccon, and
  Nijmeijer]{rijnen2019motion}
Mark Rijnen, J.~J.~Benjamin Biemond, Nathan van~de Wouw, Alessandro Saccon, and
  Henk Nijmeijer.
\newblock \href{https://doi.org/10.1109/TAC.2019.2961996}{Hybrid Systems With
  State-Triggered Jumps: Sensitivity-Based Stability Analysis With Application
  to Trajectory Tracking}.
\newblock \emph{IEEE Transactions on Automatic Control}, 65\penalty0
  (11):\penalty0 4568--4583, 2020.

\bibitem[Kong et~al.(2021{\natexlab{b}})Kong, Payne, Council, and
  Johnson]{kong2021salted}
Nathan~J. Kong, J.~Joe Payne, George Council, and Aaron~M. Johnson.
\newblock \href{https://doi.org/10.1016/j.automatica.2021.109752}{The Salted
  Kalman Filter: Kalman Filtering on Hybrid Dynamical Systems}.
\newblock \emph{Automatica}, 131:\penalty0 109752, 2021{\natexlab{b}}.

\bibitem[Smilovich et~al.(2026)Smilovich, Polani, and
  Tiomkin]{smilovich2026empowerment}
Noam Smilovich, Daniel Polani, and Stas Tiomkin.
\newblock \href{https://arxiv.org/abs/2612.09137}{Empowerment in Hybrid
  Dynamical Systems}.
\newblock \emph{arXiv preprint arXiv:2612.09137}, 2026.

\bibitem[Carloni et~al.(2007)Carloni, Sanfelice, Teel, and
  Melchiorri]{carloni2007hybrid}
Raffaella Carloni, Ricardo~G. Sanfelice, Andrew~R. Teel, and Claudio
  Melchiorri.
\newblock \href{https://doi.org/10.1109/ACC.2007.4283119}{A Hybrid Control
  Strategy for Robust Contact Detection and Force Regulation}.
\newblock In \emph{Proceedings of the American Control Conference (ACC)}, pages
  1461--1466, 2007.

\bibitem[Johansson et~al.(1999)Johansson, Egerstedt, Lygeros, and
  Sastry]{johansson1999regularization}
Karl~Henrik Johansson, Magnus Egerstedt, John Lygeros, and Shankar Sastry.
\newblock \href{https://doi.org/10.1016/S0167-6911(99)00059-6}{On the
  Regularization of {Zeno} Hybrid Automata}.
\newblock \emph{Systems \& Control Letters}, 38\penalty0 (3):\penalty0
  141--150, 1999.

\end{thebibliography}
